\documentclass{article}

\usepackage[preprint]{neurips_2026}

\usepackage[utf8]{inputenc} % allow utf-8 input
\usepackage[T1]{fontenc}    % use 8-bit T1 fonts
\usepackage{hyperref}       % hyperlinks
\usepackage{url}            % simple URL typesetting
\usepackage{booktabs}       % professional-quality tables
\usepackage{amsfonts}       % blackboard math symbols
\usepackage{nicefrac}       % compact symbols for 1/2, etc.
\usepackage{microtype}      % microtypography
\usepackage{xcolor}         % colors
\usepackage{amsmath}
\usepackage{enumitem}
\usepackage{booktabs}
\usepackage{amssymb}
\usepackage{graphicx}
\usepackage{wrapfig}   
\usepackage{tabularx}
\usepackage{array}
\usepackage{longtable}
\usepackage{stfloats}
\usepackage{booktabs}
\usepackage{makecell}
\usepackage{placeins}

\newcommand{\cut}[1]{}

\title{A Self-Improving Rubric-Generation Agent for Machine Learning Paper Reproduction}
\workshoptitle{Managing Agents that Manage Agents}

\author{%
  Zheng Zhang\textsuperscript{1}\thanks{Equal contribution.} \quad
  Dewei Feng\textsuperscript{1}\footnotemark[1] \quad
  Kefei Wang\textsuperscript{1} \quad
  Ruijie Xi\textsuperscript{1} \quad
  Xiaoshan Lin\textsuperscript{1} \\[0.3em]
  \textbf{Balakrishnan Varadarajan}\textsuperscript{1} \\[0.5em]
  \textsuperscript{1}Meta \quad
}

\begin{document}

\maketitle

\begin{abstract}
    Evaluating agents on long-horizon scientific workflows requires detailed, task-specific criteria that credit meaningful intermediate progress. PaperBench provides such criteria for machine learning paper reproduction through expert-written hierarchical rubrics, but creating them is expensive and difficult to scale. A rubric-generation agent could automate this process, yet its quality would ordinarily depend on a manually designed prompt and workflow. We ask whether such an agent can instead improve itself from experience. Starting from a minimal single-pass generator, an editor proposes revisions to its shared generation policy while keeping model weights fixed. A validation gate accepts only candidates that improve an objective combining Code Development projected score calibration, full rubric paper-derived requirement coverage, and Code Development matched-leaf agreement. The selected agent is frozen before evaluation on papers held out from optimization. On a fixed split of 20 PaperBench papers, optimization accepts four updates within 30 rounds. We additionally compare against a substantially more detailed author-designed policy, created with AI assistance but without access to development metrics, optimization outcomes, or held-out results. Across 330 held-out submissions, the final agent reduces MAE from $0.1276$ to $0.0943$, raises Spearman correlation from $0.8269$ to $0.8950$, and raises hierarchical coverage from $0.6868$ to $0.7627$. These results show that validation-gated self-improvement can improve a reusable rubric-generation policy that transfers to papers held out from optimization.
\end{abstract}

\section{Introduction}
\label{sec:introduction}
Evaluating agents on complex scientific workflows requires crediting meaningful intermediate progress, not only final outcomes. This is particularly important when a task consists of partially independent stages, such as understanding a paper, implementing its method, configuring an environment, executing experiments, debugging failures, and interpreting evidence. A single outcome-level score cannot distinguish genuine partial progress from a runnable but scientifically unfaithful implementation. Human experts can provide nuanced process level judgments, but such evaluation is costly and difficult to scale. Automated LLM judges provide a scalable alternative, but their judgments can be sensitive to evaluator design and output biases \citep{liu2023geval,zheng2023judging,dubois2024lengthcontrolled}.

Machine learning paper reproduction is a demanding instance of this problem. Given only a paper, an agent must construct an executable implementation and produce evidence supporting the paper's claims. PaperBench evaluates this process using expert-written, paper-specific rubrics containing 8,316 weighted criteria across 20 papers \citep{paperbench}.  Although these rubrics enable fine-grained evaluation, their expert authoring cost limits the scale of reproduction benchmarks and the training signals derived from them. This authoring bottleneck compounds broader reproducibility challenges in machine learning \citep{pineau2021reproducibility}.

A rubric generation agent could automate this authoring process, but its quality would ordinarily depend on manually designed instructions. We ask whether such an agent can instead improve itself from experience. Rather than optimizing a separate rubric for each paper, we improve a shared agent that maps papers to evaluators.  Model-generated scores induced by professional rubrics, together with paper-derived requirements, provide development supervision, while generalization is measured by freezing the agent and applying it to held-out papers. Given a paper $p$, the agent $G_{\theta}$ produces a hierarchical rubric $r_p$, which a downstream judge $J$ uses to evaluate a reproduction submission $s$:
\[
p \xrightarrow{G_{\theta}} r_p,
\qquad
(p,s,r_p) \xrightarrow{J}
\widehat{\operatorname{score}}(s;r_p).
\]
Here, $\theta$ denotes the shared generation policy that specifies how the agent constructs a rubric from a paper. The generated rubric determines what is evaluated, while the judge determines whether the submission satisfies its stated requirements.
\begin{figure*}[t]
    \centering
    \includegraphics[width=\textwidth]{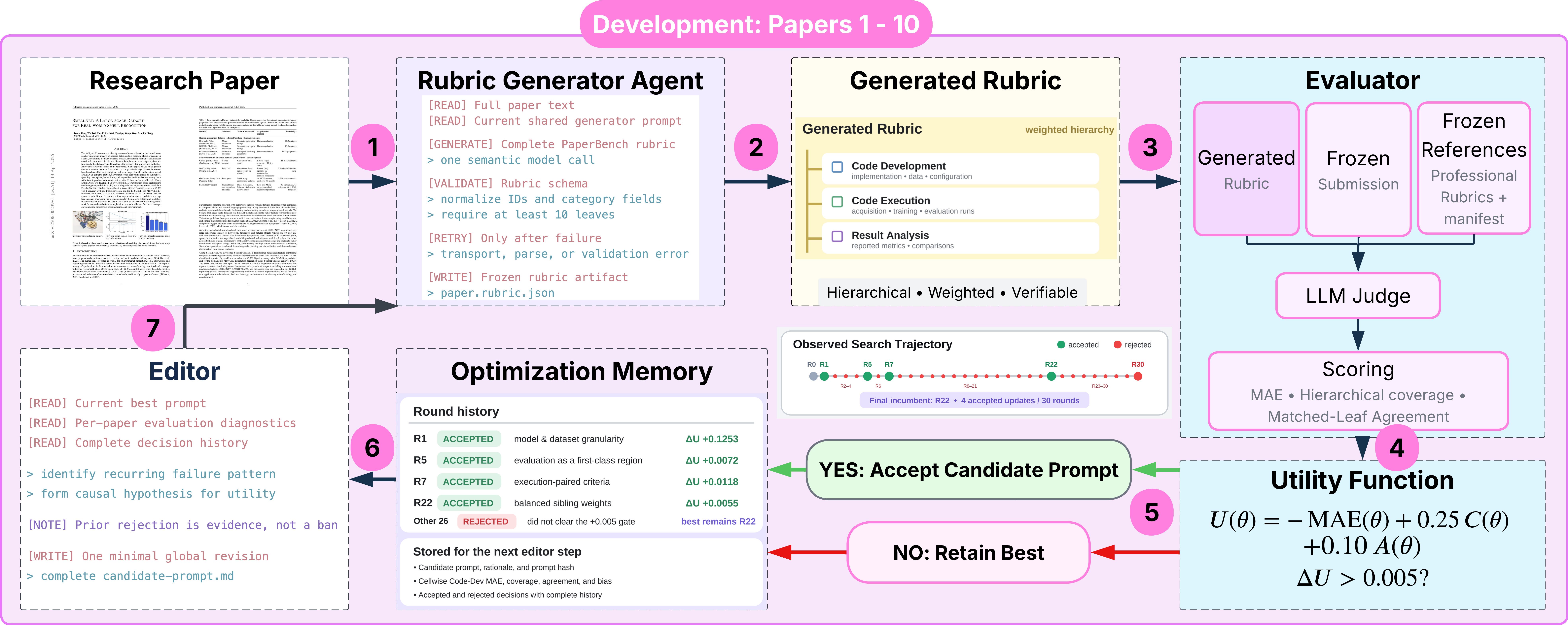}
    \caption{\textbf{Validation-gated self-improvement on development papers 1--10.}
    A weight-frozen agent generates weighted hierarchical rubrics, evaluated using
    Code Development projected submission cellwise calibration, full-rubric
    coverage of frozen paper-derived requirements, and matched-leaf agreement
    restricted to Code Development. An editor proposes global policy revisions.
    Only revisions that improve utility by more than $0.005$ are accepted, and
    memory retains both accepted and rejected proposals. Updates are accepted at
    rounds 1, 5, 7, and 22. No subsequent candidate was accepted through round 30}
    \label{fig:self_improvement_loop}
\end{figure*}

The rubric generator is a \emph{meta-agent}: rather than solving the reproduction task, it constructs the evaluator used to assess other agents. Errors in this evaluator can propagate into benchmark scores, model comparisons, and training processes that use rubric scores as rewards. Generated rubrics must be evaluated by their grading behavior, not only by their textual similarity to an expert reference. A rubric may resemble a professional rubric while containing redundant, unsupported, or weakly verifiable criteria. Conversely, a textually different rubric may capture valid paper grounded requirements and produce similar judgments. 
Therefore, we evaluate generated rubrics using complementary measures of Code Development projected behavioral calibration, full-rubric paper-derived requirement coverage, and Code Development matched-leaf outcome agreement.

We improve the shared rubric-generation agent through validation-gated updates while keeping model weights fixed. At each round, an editor may propose a global revision to its instructions or generation procedure. The candidate is evaluated on frozen development submissions and paper-derived coverage manifests, and replaces the incumbent only when utility improves by more than $0.005$. Accepted and rejected proposals are retained in optimization memory. Starting from a minimal single-pass policy, the validation gate accepts four revisions within 30 rounds, at rounds 1, 5, 7, and 22. The selected policy is then frozen before held-out evaluation. Figure~\ref{fig:self_improvement_loop} summarizes this process.

We compare the selected policy against both its minimal initialization and a more instruction-rich author-designed baseline developed independently of the optimization results. On 330 held-out submissions, the selected policy outperforms both baselines across all primary metrics. Relative to the minimal baseline, it increases hierarchical coverage from $0.6868$ to $0.7627$ and Code Development matched-leaf agreement from $0.2717$ to $0.7917$, while reducing Code-Development-projected MAE from $0.1276$ to $0.0943$ and increasing Spearman correlation from $0.8269$ to $0.8950$.

Our contributions are:
\begin{itemize}[leftmargin=1.2em, topsep=2pt, itemsep=2pt, parsep=0pt]
    \item We formulate paper rubric generation as an evaluator-level learning problem in which a shared agent is improved on development papers and frozen before held-out evaluation.
    \item We introduce a bounded, validation-gated procedure that improves a shared rubric-generation agent policy using behavioral calibration, paper-derived coverage, and matched-leaf agreement.
    \item We evaluate generated and professional rubrics on 660 frozen source-stage submissions using Code-Development-projected, submission-cellwise score error.
    \item We develop a source-driven coverage protocol based on independently extracted and frozen paper requirements, and demonstrate improved held-out calibration, ranking, and requirement coverage over both a minimal single-pass baseline and a more instruction-rich author-designed baseline.
\end{itemize}

\section{Related Work}

\paragraph{AI agents for research reproduction.}
Recent benchmarks ask whether agents can reproduce computational research: CORE-Bench targets reproducibility when code and data are available \citep{corebench}, while PaperBench evaluates reproducing machine learning papers from scratch, decomposing each task into a hierarchical, weighted rubric co-developed with the original authors so that partial progress can be scored \citep{paperbench}. Other work targets specific stages---implementing algorithms described in NLP papers \citep{scireplicate}, multi-agent paper-to-repository translation \citep{paper2code,autoreproduce}, and broader open-ended research pipelines \citep{mlrbench}. All study the reproduction agent; we instead study how to construct the paper-specific evaluators that judge it, addressing the expert rubric-authoring bottleneck exposed by PaperBench.

\paragraph{Rubric-based evaluation and automated rubric generation.}
Fine-grained rubrics are an increasingly common alternative to holistic LLM judging: LLM-Rubric calibrates multidimensional judgments to human ratings \citep{llmrubric}, and CheckEval and DnA-Eval decompose evaluation into checkable subquestions or dimensions \citep{checkeval,dnaeval}. BiGGen Bench, HealthBench, and ResearchRubrics show that instance-specific expert rubrics evaluate complex, open-ended outputs well---but at substantial authoring cost \citep{biggenbench,healthbench,researchrubrics}. Automatic construction targets that cost, by generating and validating evaluators from labeled outputs \citep{evalgen}, retrieving rubrics from related queries \citep{rubricrag}, measuring the model--expert rubric gap \citep{rubricbench}, adapting rubrics to agent trajectories \citep{adarubric}, recursively decomposing and filtering criteria \citep{rrd}, optimizing generators via meta-judge feedback \citep{dynamicrubrics}, or exploring a repository to ground verification criteria \citep{agenticrubrics}.  Rubrics on Trial instead evolves query-specific rubrics from synthetic pairwise evidence \citep{rubricsontrial}. We differ in requiring a large, weighted, hierarchical evaluator grounded in an entire paper and aimed at long-horizon reproduction repositories, and in separating textual resemblance to an expert rubric from actual grading behavior.

\paragraph{Generated rubrics for experiment reproduction.}
The closest concurrent work is by \citet{hong2026reliablerubrics}, who meta-evaluate generated PaperBench rubrics across direct prompting, in-context examples, agentic scaffolding, and distilled procedural skills, scoring them by semantic similarity and by correlation with human-rubric-induced scores; stronger scaffolds improve alignment, yet the rubrics show excessive granularity, high-score bias, and limited domain adaptation. We share their central observation---intrinsic similarity is insufficient---but rather than comparing a fixed hierarchy of generation strategies, we improve a shared rubric-generation agent from development-paper feedback, freeze it before held-out evaluation, and prohibit paper-specific test-time optimization. We assess the resulting weighted hierarchical evaluator through full-rubric paper-derived coverage, Code-Development-projected absolute calibration, Code Development matched-leaf agreement, and submission ranking. Replica also generates task-specific rubrics, validated against human rankings \citep{replica}, but uses a few broad dimensions mainly as a reward signal for post-training a replication agent; we study the construction agent itself---whether its requirements are detailed, auditable, grounded in the source paper, and behave like a professional rubric across real submissions.

\paragraph{Self-improving agents and evaluator construction.}
AFlow, Automated Design of Agentic Systems, GEPA, and Meta-Harness search over agent workflows, prompts, or harness code using empirical task-performance signals \citep{aflow,adas,gepa,metaharness}, while the Darwin G\"odel Machine extends this idea to agents that iteratively modify and validate their own implementations \citep{dgm}. Related text-space optimization methods include OPRO and DSPy \citep{yang2024opro,khattab2024dspy}. These methods primarily optimize agents that perform a target task. We instead optimize an evaluator-construction agent whose outputs are paper-specific rubrics used to assess other agents. Most closely, Learnable Assessment Skills optimizes reusable rules for rubric construction, accepting updates only when held-out validation improves \citep{assessmentskills}, but focuses on short-answer educational scoring with human labels. DecoEvo similarly evolves a reusable rubric-generator skill under decoupled objectives \citep{decoevo}, but does not target paper-reproduction evaluators or validate them against frozen reproduction submissions and source-only manifests. Our framework permits optional analysis or revision stages, but every accepted configuration in this experiment remains a one-stage generator. The empirical result is therefore validation-gated agent improvement rather than autonomous workflow discovery. This evaluator-construction setting introduces a second-order failure mode: apparent self-improvement may instead exploit errors, biases, or instability in the measurement pipeline. We therefore accept shared agent revisions through validation-gated updates, freeze the selected agent before evaluation on held-out papers, and evaluate both the generated rubrics and the process used to improve them.

\section{Problem Setup}
\label{sec:setup}

 \begin{wrapfigure}{r}{0.47\textwidth}
    \vspace{-30pt}
    \centering
    \includegraphics[width=\linewidth]{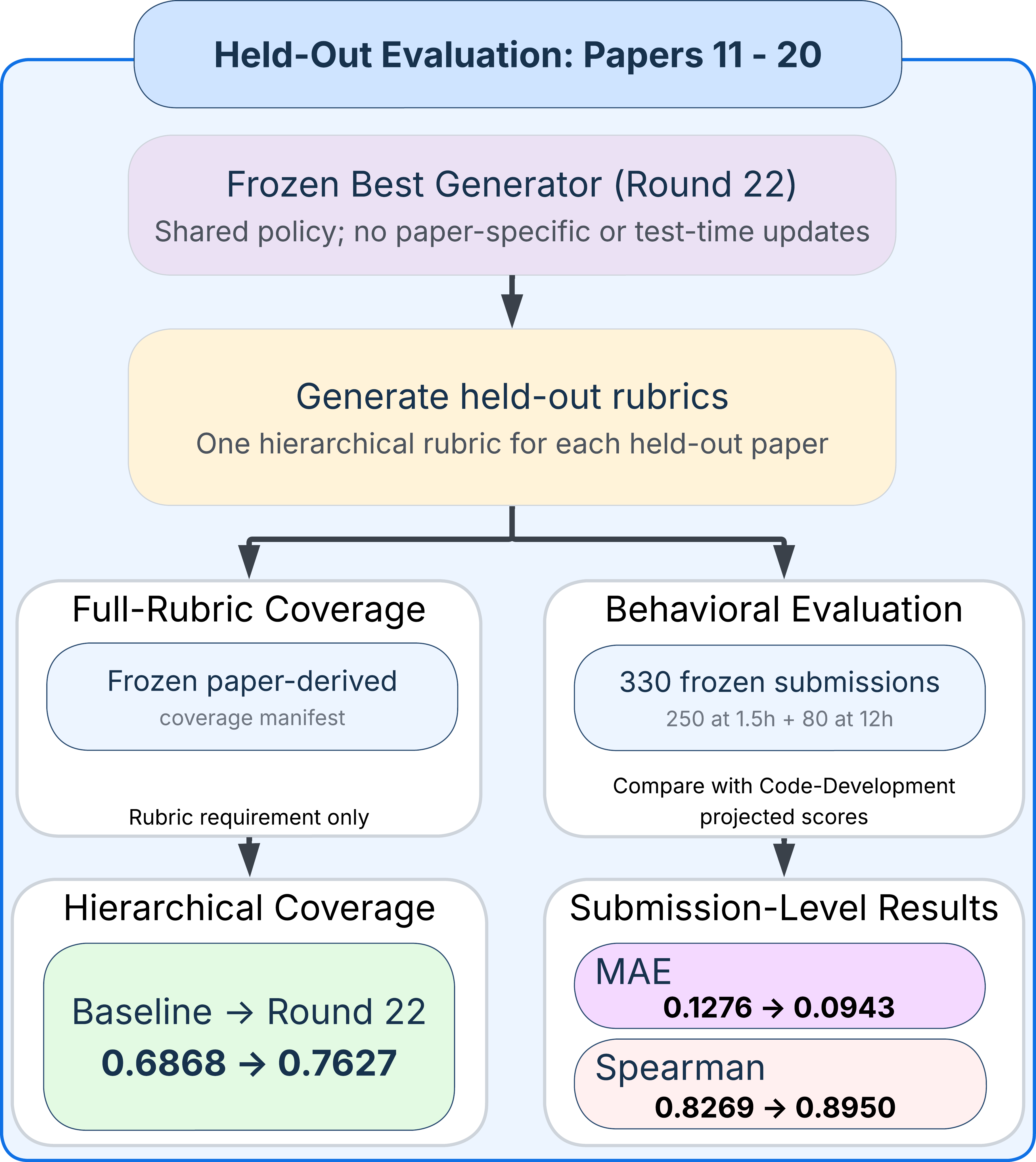}
    \caption{\textbf{Held-out evaluation.}
    The frozen round-22 generator is applied to papers 11--20 without
    paper-specific or test-time adaptation. Full-rubric coverage is measured
    against frozen paper-derived manifests, while MAE and Spearman correlation
    compare Code-Development-projected generated and professional scores over
    330 frozen submissions.}
    \label{fig:heldout_evaluation}
    \vspace{-30pt}
\end{wrapfigure}

We formulate automated paper-reproduction rubric construction as a validation-gated \textit{meta-agent optimization problem}. With the LLM backbone fixed, an editor revises a shared rubric-generation agent from development-paper feedback, retaining only revisions that improve a predefined utility on frozen submissions; the selected agent is frozen before held-out evaluation. Below we formalize the task, evaluation framework, and experimental setup for bounded self-improvement. Figure~\ref{fig:heldout_evaluation} summarizes the frozen held-out evaluation protocol.

\subsection{Problem Formulation}

Rubric generation creates a two-stage evaluation problem. We do not optimize a separate rubric for each paper. Instead, we optimize a single shared agent that converts any paper into a rubric, which serves as an evaluator of downstream submissions. The quality of the agent must be measured through the grading behavior of its generated rubrics.

Formally, for paper $p$, the shared agent $G_{\theta}$ generates a weighted hierarchical rubric

$$
r_p = G_{\theta}(p).
$$

Here, $\theta$ denotes the shared natural-language generation policy. The execution procedure is fixed throughout the experiment: for each paper, $G_{\theta}$ generates the complete rubric with one planned generation pass per attempt. 
Internal nodes organize related requirements, while each leaf $\ell\in L(r_p)$ defines an independently verifiable criterion $c_\ell$. The fixed judge assigns each criterion an outcome $z_\ell(s)=J(p,s,c_\ell)$. Following PaperBench, hierarchical node weights are normalized into effective leaf weights $w_\ell$ satisfying $\sum_{\ell}w_\ell=1$. Because the frozen submissions come from PaperBench's Code Development condition, behavioral evaluation retains the Code Development leaves $L_{\mathrm{CD}}(r_p)$ and renormalizes their effective weights. The projected submission score is

$$
\widehat{y}(s;r_p)
=
\frac{\sum_{\ell\in L_{\mathrm{CD}}(r_p)}w_\ell z_\ell(s)}
{\sum_{\ell\in L_{\mathrm{CD}}(r_p)}w_\ell}.
$$

Code Execution and Result Analysis leaves remain in the complete rubric but do not contribute to this behavioral score.

The generated rubric determines what is evaluated and its relative
importance, while the judge determines whether each criterion is satisfied.
The complete weight-normalization procedure appears in
Appendix~\ref{app:weights}.

For comparison, let $r_p^*$ denote PaperBench's professional rubric and $\widehat{y}(s;r_p^*)$ its Code-Development-projected reference score. We apply $r_p$ and $r_p^*$ to the same frozen submissions and compare their projected scores. This evaluates behavioral agreement rather than textual similarity. We treat $r_p^*$ as a strong operational reference, but not as exhaustive ground truth, because it may omit valid paper-grounded requirements or incorporate author knowledge not explicitly stated in the paper \citep{paperbench}.

\subsection{Data Split and Frozen Submissions}

We use a fixed paper-level split of the 20 PaperBench tasks. Papers 1--10 form the development set used to revise and select the shared generation policy, while papers 11--20 remain held out until the final policy is frozen. The split is fixed before optimization, and no held-out result influences policy proposals, utility calculations, acceptance decisions, or stopping decisions.

Each split contains the same evaluation structure: 250 submissions generated under a 1.5-hour budget and 80 generated under a 12-hour budget, for 330 submissions in total. Within each split, all candidate agent configurations are evaluated on the same frozen submissions, and the corresponding professional-rubric scores are reused. This paired design ensures that differences in evaluation results reflect the generated rubrics rather than variation in the underlying reproduction attempts. These submissions are frozen source-stage repositories rather than independently executed reproductions; Appendix~\ref{app:implementation} describes the available execution and result evidence and the resulting scope of our evaluation.

\subsection{Baseline Generators}
\label{sec:baselines}

Our minimal baseline is a manually specified single-pass policy derived from PaperBench \citep{paperbench}. It requests a weighted hierarchical rubric in the required JSON schema using only the valid task-category labels, without examples, retrieval, development feedback, paper-specific guidance, or manual editing. Each rubric is generated in one planned generation pass per attempt. This prompt defines the initial policy $\theta_0$.

We also evaluate a more detailed author-designed single-pass baseline, drafted from prior experience with AI assistance. It was created without access to development metrics, the round-22 policy, or its accepted revisions, and fixed before held-out evaluation. It otherwise uses the same model, inputs, schema, generation procedure, and evaluation protocol.

\subsection{Evaluation Signals}
\label{sec:signals}

Evaluating rubric quality is challenging because a rubric may appear plausible while producing inaccurate judgments. We treat the professional rubric and its judgments on frozen submissions as operational reference supervision, making optimization of the rubric-generation agent analogous to supervised learning at the evaluator level. Because professional rubrics may not exhaust all valid paper-grounded requirements, we use three complementary signals: behavioral calibration, paper-derived requirement coverage, and matched-leaf outcome agreement.

\paragraph{Behavioral calibration.}
Behavioral calibration measures whether generated and professional rubrics assign similar Code-Development-projected scores to the same submissions. Let $y_i^{\mathrm{gen}}$ and $y_i^{\mathrm{prof}}$ denote the projected scores assigned to submission $i$ by the generated and professional rubrics, respectively. We measure submission-cellwise absolute calibration using

\begin{center}
    $
    \operatorname{MAE}(\theta)
    =
    \frac{1}{N}
    \sum_{i=1}^{N}
    \left|
    y_i^{\mathrm{gen}}-y_i^{\mathrm{prof}}
    \right|,
    $
\end{center}

where $N$ is the number of submissions and the absolute error is computed before aggregation. Lower MAE indicates closer Code-Development score agreement between the generated and professional evaluators; repeated submissions are not averaged before computing error.

\paragraph{Paper-derived coverage.}
Professional rubrics are strong reference evaluators but may include author knowledge not stated in the paper or omit valid paper-grounded requirements. Therefore, we construct a second reference for completeness. For each paper, a manifest extractor sees only the paper and enumerates its reproducible artifacts and associated requirements, including methods, datasets, configurations, experiments, metrics, ablations, and reported results. The extractor never sees a generated rubric. Each manifest is schema-validated, frozen, and reused for every candidate agent configuration.

A separate judge labels each manifest requirement as \{\textsc{Full}, \textsc{Partial}, \textsc{Absent}\}, receiving credit $\{1,0.5,0\}$. Hierarchical coverage evaluates the complete generated rubric, including all task categories, first measuring the importance-weighted fraction of requirements covered within each artifact and then aggregating these scores according to artifact importance. We average this score across papers to obtain $C(\theta)$. The complete definition appears in Appendix~\ref{app:coverage-evaluation}.

\paragraph{Matched-leaf outcome agreement.}
We match generated and professional leaves using Jaccard overlap between their lowercased requirement tokens, retaining pairs with similarity at least $0.3$. For each matched pair whose generated and professional leaves are both labeled Code Development, we compare the leaf-level scores assigned to the same submission. We define $A(\theta)$ as the mean proportion of matched pairs with identical scores. Because unmatched criteria do not contribute, this is a local agreement diagnostic rather than a completeness measure.

Spearman correlation is intentionally excluded from development optimization. We compute it only during held-out evaluation to measure whether the frozen agent preserves submission rankings without directly optimizing that metric.

\section{Policy Improvement}
\label{sec:method}

We investigate automated validation-gated improvement of a shared rubric-generation agent. The loop proposes and evaluates global changes to the generator's instructions. Model weights remain fixed throughout optimization.

\paragraph{Candidate updates.}
At round $t$, the editor receives the incumbent policy $\theta_t$, aggregate
development metrics, per-paper diagnostics, missing manifest requirements, up
to six unmatched professional-rubric criteria per development paper,
generated-versus-professional category-weight summaries, signed score bias,
and previous proposal outcomes. This development-only feedback is provided to
the editor, not directly to the rubric generator. It proposes one global revision $\tilde{\theta}_{t+1}$ and an accompanying rationale. A programmatic validator rejects malformed or duplicate candidates before evaluation. Each valid candidate is used to generate rubrics for all development papers and is evaluated using the same frozen submissions, professional scores, and coverage manifests as the incumbent.

\paragraph{Utility Function and Acceptance Rule.}

We combine the development signals from Section~\ref{sec:signals} into the following utility:

  $$
  U(\theta)
  =
  -\operatorname{MAE}(\theta)
  +0.25\,C(\theta)
  +0.10\,A(\theta),
  $$

where $C(\theta)$ is mean hierarchical coverage and $A(\theta)$ is mean matched-leaf outcome agreement. A candidate is accepted when

$$
\theta_{t+1}
=
\begin{cases}
\tilde{\theta}_{t+1},
& \text{if }
U(\tilde{\theta}_{t+1})-U(\theta_t)>0.005,\\
\theta_t,
& \text{otherwise}.
\end{cases}
$$

MAE receives the largest effective weight because score calibration is the primary behavioral objective. These coefficients and the acceptance margin are fixed before held-out evaluation.

\paragraph{Optimization Memory.}

After each round, we record the candidate policy, prompt hash, editor rationale, evaluation metrics, utility difference, and acceptance decision. This optimization memory is provided to the editor in subsequent rounds, allowing it to avoid exact duplicates while treating prior rejections as evidence rather than permanent bans on a strategy. Both accepted and rejected proposals are retained, making the optimization trajectory inspectable.

\paragraph{Bounded Search.}

The optimization protocol evaluates 30 candidate revisions on the development set. This search uses the same development papers, submissions, manifests, and acceptance rule; it never accesses held-out evaluation results. After the search, the final incumbent policy is frozen and applied to the held-out papers without paper-specific tuning, manual rubric editing, or test-time adaptation. Spearman correlation is not used during this search and is computed only during held-out evaluation. The minimal policy serves as the optimization seed. The author-designed baseline is evaluated only as an independent comparator and does not influence policy proposals, utility calculations, acceptance decisions, or stopping decisions. The exact seed policy, editor prompt, and selected round-22 policy are reproduced in Appendix~\ref{app:prompt-artifacts}.

% \paragraph{Manual Workflow Improvement.}

% As a complementary human-designed intervention, we introduce \emph{artifact-chunked generation}. Single-response generation requires the model to identify and represent all reproducible requirements within one output, which can lead to omissions even when sufficient output tokens are available. The revised workflow first enumerates the paper's reproducible artifacts, including methods, datasets, configurations, experiments, ablations, metrics, and reported results. It then generates a separate rubric subtree for each artifact before validating, deduplicating, weighting, and merging the subtrees into a complete hierarchical rubric.

\section{Results}
\label{sec:results}

We organize our evaluation around the two research questions:

\begin{enumerate}[label=\textbf{RQ\arabic*:}, leftmargin=*, nosep]
  \item Can validation-gated development improve the shared
  rubric-generation policy, and what global changes does it accept?

  \item Does the frozen improved policy transfer to held-out papers, and how does its Code-Development-projected behavioral validity and paper-derived completeness compare with both baselines?
  
\end{enumerate}

All held-out comparisons use the same 330 frozen submissions, and no held-out result is used for policy selection.  Rubric generation, policy editing, and submission grading use Claude Opus 4.8, while manifest extraction and coverage judging use Claude Sonnet 5; complete settings appear in Appendix~\ref{app:implementation}.

% \subsection{Models and Implementation Details}

% Rubric generation, policy editing, and submission grading use Claude Opus 4.8, while manifest extraction and coverage judging use Claude Sonnet 5. The same grading model is applied to generated and professional rubrics. Model weights remain fixed across all conditions. Additional configuration details, including token budgets, decoding settings, retry policies, prompt hashes, and API-call counts, are provided in Appendix~\ref{app:implementation}.

% \input{figures/round7_summaries}

\subsection{RQ1: Development-Time Policy Improvement}

% ---------------------------------------------------------------------------
% RQ1: development trajectory
% ---------------------------------------------------------------------------
\begin{table*}[t]
\centering
\caption{\textbf{Development-set baselines and accepted-policy trajectory.} Four accepted updates increase utility from $0.0686$ to $0.2183$ and reduce Code-Development-projected, submission-cellwise MAE from $0.1293$ to $0.0690$. Because acceptance is determined by the fixed composite objective, utility is the primary development-time selection statistic, while MAE, coverage, and agreement diagnose its component trade-offs. Round 7 achieves the highest matched-leaf agreement among accepted policies, while round 22 achieves the lowest MAE, highest coverage, and best overall utility. Coverage is measured over the full generated rubric; agreement is measured over matched Code Development leaves. Leaves are totals across the ten development papers. Higher is better except for MAE.}
\label{tab:development-trajectory}
\small
\vspace{5pt}
\setlength{\tabcolsep}{5pt}
\begin{tabular}{lrrrrrr}
\toprule
\textbf{Policy} & \textbf{Leaves} & \textbf{MAE $\downarrow$} &
\textbf{Coverage $\uparrow$} & \textbf{Agreement $\uparrow$} &
\textbf{Utility $\uparrow$} & \textbf{$\Delta U$} \\
\midrule
Seed ($\theta_0$) & 192 & 0.1293 & 0.6657 & 0.3144 & 0.0686 & -- \\
Author-designed & 131 & 0.0915 & 0.7395 & 0.3772 & 0.1311 & -- \\
\midrule
Round 1 & 359 & 0.0723 & 0.7560 & 0.7720 & 0.1939 & +0.1253 \\
Round 5 & 376 & 0.0775 & 0.8073 & 0.7672 & 0.2011 & +0.0072 \\
Round 7 & 420 & 0.0741 & 0.8064 & \textbf{0.8529} & 0.2129 & +0.0118 \\
Round 22 & 391 & \textbf{0.0690} & \textbf{0.8168} & 0.8310 &
\textbf{0.2183} & +0.0055 \\
\bottomrule
\end{tabular}
\vspace{-10pt}
\end{table*}

Table~\ref{tab:development-trajectory} compares the development-set baselines and summarizes the accepted-policy trajectory. Starting from the minimal baseline, four updates are accepted during the 30-round optimization protocol, at rounds 1, 5, 7, and 22. Together, these updates increase utility from $0.0686$ to $0.2183$ and reduce MAE from $0.1293$ to $0.0690$. Hierarchical coverage increases from $0.6657$ to $0.8168$, while matched-leaf outcome agreement increases from $0.3144$ to $0.8310$.

The intermediate results demonstrate why multiple evaluation signals are necessary. Round 5 improves coverage over round 1 but slightly worsens MAE, whereas round 7 produces the highest matched-leaf agreement among accepted policies. Round 22 achieves the best overall utility and the lowest accepted-policy MAE while preserving the coverage and agreement gains.

The accepted updates are interpretable. Round 1 adds separate, concrete leaves for each model and dataset acquisition requirement. Round 5 treats evaluation and measurement as a first-class rubric region. Round 7 pairs acquisition, training, and metric-computation requirements with corresponding execution criteria. Round 22 distributes weight more evenly among comparably central sibling leaves. Together, these changes improve rubric decomposition, evaluation coverage, execution criteria, and weight allocation.

We continue the development-only search through round 30 using the same acceptance objective. No proposal after round 22 exceeds the acceptance margin, leaving the final policy unchanged for the remaining eight proposals. Appendix~\ref{app:optimization} provides the complete round-by-round trajectory, including the proposed changes, evaluation outcomes, and reasons for acceptance or rejection.

\subsection{RQ2: Held-Out Performance}

% ---------------------------------------------------------------------------
% RQ2: principal held-out comparison
% ---------------------------------------------------------------------------
\begin{table*}[t]
\centering
\caption{\textbf{Held-out performance of rubric-generation policies.}
  Comparison on papers 11--20 and 330 frozen submissions. Round 22 was selected
  using development data only and frozen before evaluation. Its improvement in
  ranking, which is excluded from the utility, suggests generalization beyond the
  directly optimized components. Best values are bolded.}
\label{tab:heldout-main}
\small
\vspace{5pt}
\setlength{\tabcolsep}{5pt}
\begin{tabular}{lrrr}
\toprule
\textbf{Metric} &
\textbf{Minimal baseline} &
\textbf{Author-designed baseline} &
\textbf{Final policy (R22)} \\
\midrule
Total leaves & 198 & 124 & 407 \\
MAE $\downarrow$ & 0.1276 & 0.1297 & \textbf{0.0943} \\
Hierarchical coverage $\uparrow$ & 0.6868 & 0.7075 & \textbf{0.7627} \\
Matched-leaf agreement $\uparrow$ & 0.2717 & 0.4370 & \textbf{0.7917} \\
Spearman $\rho$ $\uparrow$ & 0.8269 & 0.8328 & \textbf{0.8950} \\
Mean within-paper Spearman $\uparrow$ & 0.8770 & 0.8883 & \textbf{0.9331} \\
Score-range ratio $\rightarrow 1$ & 1.0534 & 1.0113 & \textbf{1.0038} \\
\bottomrule
\end{tabular}
\vspace{-10pt}
\end{table*}

\paragraph{Behavioral validity.} Table~\ref{tab:heldout-main} compares the frozen round-22 policy with both the minimal baseline and the independently developed author-designed baseline. The final policy outperforms both comparators across all primary held-out metrics. Relative to the minimal baseline, the final policy improves every behavioral metric reported in Table~\ref{tab:heldout-main}. Across the complete metric set in Appendix~\ref{app:additional-results}, signed score bias also moves closer to zero. MAE decreases from $0.1276$ to $0.0943$, a relative reduction of $26.1\%$. This improvement holds for both submission budgets: MAE decreases from $0.1178$ to $0.0890$ on the 1.5-hour submissions and from $0.1581$ to $0.1109$ on the 12-hour submissions. RMSE also decreases from $0.1909$ to $0.1443$. The author-designed baseline improves coverage, matched-leaf agreement, and ranking over the minimal baseline, but the final policy provides further gains on each measure while also achieving substantially lower MAE.

The final policy better preserves differences in submission quality. Overall Spearman correlation increases from $0.8269$ to $0.8950$, Kendall's $\tau_b$ from $0.6604$ to $0.7411$, and pairwise rank agreement from $0.8349$ to $0.8731$. Mean within-paper Spearman correlation increases from $0.8770$ to $0.9331$. The generated-to-professional score-range ratio moves from $1.0534$ to $1.0038$, indicating that the final policy more closely reproduces the professional rubric's within-paper score dispersion. Signed bias moves closer to zero, from $+0.0251$ to $+0.0180$, suggesting that the broader improvements cannot be explained by a simple global shift in scores.

\paragraph{Paper-derived completeness.} The final policy also improves completeness relative to the frozen paper-derived manifests.  Hierarchical coverage increases from $0.6868$ (95\% CI $[0.6486,0.7228]$) to $0.7627$ ($[0.7373,0.7881]$). The \textsc{Full} requirement rate rises from $0.5647$ to $0.6674$, the \textsc{Absent} rate falls from $0.2358$ to $0.1549$, and full recall on maximum-importance requirements increases from $0.7630$ to $0.7907$. The final policy produces 407 leaves across the ten held-out papers, compared with 198 for the minimal baseline, while also improving behavioral calibration. However, leaf count alone is not a measure of completeness; the manifest-based evaluation measures which paper requirements are actually represented. Detailed coverage results appear in Appendix~\ref{app:coverage}.

\cut{
\subsection{Artifact-Chunked Generation}

\textcolor{red}{TODO: Report the artifact-chunked generation results. Compare the minimal and round-7 policies under single-pass and artifact-
chunked generation using leaf count, generation calls, MAE, hierarchical coverage, Spearman correlation, score-range ratio, and generation cost.}}

\section{Discussion}
\label{sec:discussion}

\paragraph{Rubric generation as evaluator-level learning.}
Rather than optimizing a separate rubric for each paper, we use development feedback to improve a shared rubric-generation agent and evaluate its transfer to papers held out from optimization. The accepted revisions are global and interpretable changes to the agent's instructions; all accepted configurations retain a one-stage generation workflow. The resulting improvements in behavioral agreement and paper-derived coverage provide initial evidence that reusable principles and procedures for rubric construction can be learned without modifying model weights. The final agent outperforms not only its minimal initialization but also an independently developed, more instruction-rich author-designed baseline. This suggests that validation-gated improvement provides value beyond simply replacing a sparse initial prompt with additional manually written guidance.

\paragraph{Utility design and evaluator uncertainty.}
MAE, paper-derived coverage, and matched-leaf agreement capture complementary properties: a candidate agent can improve coverage while worsening calibration. Although a fixed weighted sum is simple and inspectable, its coefficients encode assumptions about their relative importance. Future objectives could incorporate criterion groundedness, judge consistency, worst-case per-paper performance, redundancy, and generation cost, or use constrained and Pareto-based optimization. Any learned utility would require a separate validation set to prevent objective design from adapting to held-out results. Moreover, professional rubrics may omit valid requirements, while extracted manifests may contain errors or reflect extractor and judge biases. We therefore claim that the final agent achieves a better balance under the current protocol, not that it produces a uniquely correct rubric.

\paragraph{Limitations and future work.}
Our evaluation uses one fixed split of 20 PaperBench papers, one optimization trajectory, and a fixed submission corpus. Broader evidence requires repeated paper-level splits, additional research domains, multiple generation and judging runs, human audits of criterion validity, and tests of transfer across model families. Allowing workflow revisions also expands the search space and the risk of overfitting to frozen submissions, artifact-structured manifests, or judge behavior. Because all accepted configurations remain one-stage generators, the present study does not establish the quality--cost trade-offs of multi-stage generation. The present study includes 500 shorter-budget and 160 longer-budget submissions; future benchmarks should include more agents, model families, compute budgets, and independent attempts to test calibration across weak, intermediate, and strong submissions. Ultimately, automated rubric construction could extend PaperBench-style evaluation to every eligible computational paper in a conference, enabling systematic study of both scientific-agent capabilities and how readily published work can be reproduced from the information it provides. The author-designed baseline represents one policy created by the authors, with AI assistance, and should not be interpreted as an upper bound on manual policy design. Evaluating multiple policies written independently by different authors would provide a stronger estimate of author-designed baseline performance.

\section{Conclusion}
\label{sec:conclusion}

We formulate automated rubric construction for ML paper reproduction as a shared evaluator-learning problem and introduce a validation-gated self-improvement process that revises the shared policy of a rubric-generation agent. Starting from a minimal single-pass generator, the process accepts four interpretable revisions over 30 rounds, with all accepted configurations retaining one-stage generation. The selected policy transfers without paper-specific tuning to 10 held-out papers and 330 submissions, outperforming both its minimal initialization and a more instruction-rich author-designed baseline across all primary metrics, reducing Code-Development-projected MAE from $0.1276$ to $0.0943$, increasing Spearman correlation from $0.8269$ to $0.8950$, and increasing hierarchical coverage from $0.6868$ to $0.7627$. These results show that validation-gated agent-policy improvement can strengthen both behavioral validity and paper-derived completeness, supporting automated rubric generation as a path toward scaling PaperBench-style evaluation to larger and more diverse collections of papers, agents, and reproduction attempts.

\section{Responsible-use statement.}
  Automated rubric generation may reduce evaluator-authoring costs, but inaccurate,
  unsupported, or biased criteria could distort benchmark comparisons and training
  rewards when deployed at scale. Generated rubrics should therefore not replace
  expert review in high-stakes settings. We recommend auditing criteria for
  paper grounding, redundancy, and category balance; retaining human override and
  versioned decision logs; and limiting conclusions to the evidence available to
  the evaluator. Our present evaluation is restricted to source-stage Code
  Development behavior and should not be interpreted as establishing end-to-end
  reproduction success.

\newpage

{\footnotesize
\bibliographystyle{plainnat}
\bibliography{refs}
}

%%%%%%%%%%%%%%%%%%%%%%%%%%%%%%%%%%%%%%%%%%%%%%%%%%%%%%%%%%%%

\newpage
\appendix

\section{Experimental Configuration}
\label{app:implementation}

\subsection{Paper Split and Submission Corpus}

We use the 20 PaperBench tasks with a fixed paper-level split: papers 1 to 10 form the development set and papers 11 to 20 form the held-out set. The split is fixed before optimization. No held-out scores, rubrics, or diagnostics are provided to the editor or used for policy selection.

Our corpus contains 660 frozen submissions produced by five agent models: Claude 4.5 Haiku, Claude 4.6 Sonnet, Claude 4.8 Opus, Gemini 2.5 Flash, and Gemini 3.1 Pro. For the 1.5-hour condition, we use five independent attempts for every paper-model pair, yielding 25 submissions per paper and 500 submissions in total. For the 12-hour condition, we retain one validated successful archive per paper-model pair plus three additional Claude 4.8 Opus attempts per paper, yielding eight submissions per paper and 160 submissions in total. Failed or corrupted attempts are excluded based on run and archive validity, without consulting downstream rubric scores. Table~\ref{tab:submission-corpus} summarizes the fixed submission corpus.

\paragraph{Scope of submission evidence.}
The submissions were produced under PaperBench's Code Development condition and therefore represent frozen repository states rather than outputs from a standardized reproduction phase. Each archive contains the implementation produced by the agent, including source code, configurations, dependency specifications, execution scripts, and documentation. Some repositories also contain artifacts created during authoring, such as test logs, JSON or CSV result summaries, figures, and checkpoints; however, these artifacts are not guaranteed, and the archives contain no separately executed \texttt{submission\_executed.tar.gz} or standardized post-hoc reproduction output.

We nevertheless apply the complete rubric to both generated and professional conditions because the comparison is evidence-constrained and paired. For reported behavioral metrics, we retain only Code Development leaves and renormalize their effective weights within each rubric. The judge may award Code Execution or Result Analysis credit only when the frozen repository contains explicit supporting evidence; otherwise, those criteria receive no credit. Both rubrics evaluate exactly the same repository state, so differences in their Code-Development-projected scores reflect differences in criterion selection, weighting, and grading behavior rather than differences in available evidence. Accordingly, our results evaluate agreement between rubrics on source-stage submissions; they should not be interpreted as measuring end-to-end reproduction success after independent execution.

\subsection{Models and Inference Settings}

Table~\ref{tab:model-settings} summarizes the model assignments and output budgets. Within each role, the model snapshot remains fixed throughout the experiment. The temperature field is omitted for all calls rather than being explicitly set to zero.

Rubric generation, policy editing, manifest extraction, and coverage evaluation use an Anthropic-compatible messages interface. Submission grading uses the OpenAI-compatible interface required by the PaperBench judge. The grading context window is configured to one million tokens. Exact provider endpoints and model aliases are recorded in the released run manifests.

\paragraph{Configuration rationale.}
The paper-level split tests transfer without allowing policy adaptation to held-out papers, while the frozen submission corpus enables paired comparisons that isolate changes in rubric behavior. Multiple agent models, repeated short-budget attempts, and longer-budget attempts provide submissions with different quality levels and sources of variation. We use the same grading model for generated and professional rubrics to avoid introducing a judge-model confound, while a separate model constructs and evaluates the source-derived coverage signal. Coverage manifests are extracted without access to any rubric and frozen across policies so that the evaluation target cannot adapt to the candidate being measured. Each candidate generates one rubric per paper, keeping generation budgets equal across policy comparisons.

\subsection{Rubric Generation and Validation}

Each candidate policy generates one rubric independently for each development paper using one planned generation pass per attempt. The generator receives the paper text and shared prompt but no author code, retrieval context, examples, professional rubric, or paper-specific intervention. Its output must satisfy the PaperBench rubric schema and contain at least ten leaves. Failed generation or validation attempts are retried up to three times.

After generation, deterministic normalization repairs identifiers and required schema fields. It does not modify criterion text, weights, or hierarchy. All generated rubrics, including those from rejected policy proposals, are retained.

The editor may make up to three attempts to produce a valid proposal. A proposal must contain one system section, one user section, and exactly one paper-text placeholder; it must also differ from every previously evaluated policy.

\subsection{Submission Grading}

For every submission, the PaperBench judge receives the paper, submission repository, and either the generated or professional rubric. It evaluates every leaf and deterministically aggregates the resulting leaf scores using the rubric's hierarchical weights. Behavioral metrics then project both scored trees onto their Code Development leaves and renormalize the surviving weights. The same Claude Opus 4.8 judge is used for both rubric conditions.

Each paper-submission-rubric combination is graded once. Professional-rubric grades are computed once and reused across candidate policies. Grading failures are retried up to three times, and outputs containing invalid leaf judgments are rejected.

\subsection{Coverage and Matched-Leaf Evaluation}
\label{app:coverage-evaluation}

Let $a$ index artifacts, $q$ index requirements within an artifact, $w_a$ denote artifact importance, $v_{aq}$ denote requirement importance, and $c_{aq}\in\{0,0.5,1\}$ denote coverage credit. For paper $p$,

$$
C_p(\theta)
=
\frac{
\sum_a w_a
\left(
\frac{\sum_q v_{aq}c_{aq}}{\sum_q v_{aq}}
\right)
}{
\sum_a w_a
}.
$$

Across a paper set $\mathcal{D}$, we compute

$$
C(\theta)
=
\frac{1}{|\mathcal{D}|}
\sum_{p\in\mathcal{D}} C_p(\theta).
$$

The inner term normalizes coverage within each artifact, preventing artifacts with many requirements from dominating the score. The outer term weights artifacts by their importance.

For each paper, Claude Sonnet 5 extracts one source-only coverage manifest without access to either generated or professional rubrics. Every manifest requirement must include a supporting quotation that can be located in the paper. Extraction permits up to ten schema-validation attempts, after which the validated manifest is frozen and reused for every policy.

During coverage evaluation, the judge sees all generated rubric leaves and at most eight manifest requirements per batch. It labels each requirement \textsc{Full}, \textsc{Partial}, or \textsc{Absent}. Coverage calls permit three schema attempts; the initial 16,384-token output budget is increased only when a completion is truncated.

For matched-leaf agreement, generated and professional criteria are matched using Jaccard overlap between lowercased alphanumeric tokens in their requirement text. Every pair with similarity at least $0.3$ is retained, after which agreement is restricted to pairs whose generated and professional leaves are both labeled Code Development. The threshold of $0.3$ was fixed before policy optimization as a permissive criterion intended to retain related leaves despite differences in phrasing. For each submission, agreement is the fraction of matched pairs receiving identical leaf-level scores. Because matching is many-to-many and excludes unmatched leaves, this metric is interpreted as a local diagnostic rather than a completeness measure.

Coverage confidence intervals use 10,000 paper-level bootstrap samples with seed 17. The paper is the resampling unit because coverage is measured once per paper-rubric pair.

\begin{table}[t]
  \centering
  \caption{\textbf{Frozen submission corpus across 20 papers.} The 1.5-hour condition
  contains five independent attempts for every model--paper pair across five
  agent models. The original 12-hour condition contains one attempt per
  model--paper pair, and the expanded corpus adds three validated Claude Opus
  attempts per paper (tries 2, 5, and 6). The additional attempts were selected
  using source-run and archive validity without consulting rubric scores. Each
  paper therefore has 33 submissions, yielding 330 submissions per paper split
  and 660 overall. Every rubric policy grades the same frozen repositories,
  enabling paired comparisons; the expanded 12-hour condition is not
  model-balanced.}
  \label{tab:submission-corpus}
  \small
  \begin{tabular}{llrr}
    \toprule
    \textbf{Budget} & \textbf{Sampling} &
    \textbf{Per paper} & \textbf{Total} \\
    \midrule
    1.5 hours & Five models $\times$ five attempts & 25 & 500 \\
    12 hours, original & Five models $\times$ one attempt & 5 & 100 \\
    12 hours, additional & Claude Opus tries 2, 5, and 6 & 3 & 60 \\
    \midrule
    All submissions & -- & 33 & 660 \\
    \bottomrule
  \end{tabular}
\end{table}

\begin{table}[t]
  \centering
  \caption{\textbf{Models and inference settings.} Claude Opus 4.8 is held fixed for
  rubric generation, prompt editing, and submission grading, so differences
  across optimization rounds arise from changes to the shared generator prompt
  rather than model updates. Claude Sonnet 5 provides the complementary
  paper-derived coverage signal: source-only manifests are extracted
  independently, frozen across prompt candidates, and evaluated without using
  the generator snapshot. The temperature field is omitted for all calls.}
  \label{tab:model-settings}
  \small
  \begin{tabular}{lcc}
    \toprule
    \textbf{Component} & \textbf{Model} & \textbf{Maximum output} \\
    \midrule
    Rubric generation   & Claude Opus 4.8 & 32,768 tokens \\
    Prompt editing      & Claude Opus 4.8 & 12,000 tokens \\
    Submission grading  & Claude Opus 4.8 & 4,096 tokens \\
    Manifest extraction & Claude Sonnet 5 & 32,768 tokens \\
    Coverage judging    & Claude Sonnet 5 & 16,384 tokens/batch \\
    \bottomrule
  \end{tabular}
\end{table}

\section{Extended Related-Work Comparison}
\label{app:related-work}

Table~\ref{tab:related-work-comparison} separates two lines of work that are
especially relevant to our setting. PaperBench, Hong et al., and Replica are
the closest domain-specific comparisons because they evaluate research or
experiment reproduction. However, they do not improve one shared
rubric-generation policy on development papers and then freeze it for transfer
to papers held out from optimization. Conversely, Assessment Skills, Dynamic Rubrics, and DecoEvo optimize reusable rubric-construction rules or skills, but do not study
paper-specific evaluators for long-horizon research reproduction.

DecoEvo is the closest methodological comparison: it evolves a reusable
rubric-generator skill in text space using objectives decoupled from solver
performance and evaluates transfer across held-out tasks
\citep{decoevo}. Our work instead isolates evaluator construction in the PaperBench setting, evaluates generated rubrics on frozen source-stage reproduction submissions,
and combines behavioral calibration with independently extracted paper-derived
requirements. Thus, our central distinction is not automatic
rubric generation alone, but the combination of shared-policy improvement,
paper-level transfer, source-derived coverage, and downstream behavioral
validation.

\begin{table*}[t]
  \centering
  \caption{\textbf{Comparison with representative work on automatic rubric
  construction and evaluation.} The closest domain-specific studies generate
  rubrics for research reproduction but do not optimize and freeze a shared
  generator policy; the closest optimization studies improve reusable rubric
  rules but do not evaluate paper reproduction using frozen repositories and
  independent paper-derived coverage. A checkmark denotes explicit support, a
  triangle denotes partial support or a related but different setting, and a
  dash indicates that the property is not central or not reported.}
  \label{tab:related-work-comparison}
  \scriptsize
  \setlength{\tabcolsep}{3.2pt}
  \renewcommand{\arraystretch}{1.12}
  \resizebox{\textwidth}{!}{%
  \begin{tabular}{lcccccccc}
    \toprule
    \textbf{Work} &
    \makecell{\textbf{ML paper}\\\textbf{reproduction}} &
    \makecell{\textbf{Automatic}\\\textbf{rubrics}} &
    \makecell{\textbf{Weighted}\\\textbf{hierarchy}} &
    \makecell{\textbf{Global policy}\\\textbf{improvement}} &
    \makecell{\textbf{Frozen}\\\textbf{transfer}} &
    \makecell{\textbf{Independent}\\\textbf{source coverage}} &
    \makecell{\textbf{Behavioral}\\\textbf{validation}} &
    \makecell{\textbf{Absolute}\\\textbf{calibration}} \\
    \midrule
    PaperBench~\citep{paperbench}
      & \checkmark & -- & \checkmark & -- & -- & -- & -- & -- \\
    Hong et al.~\citep{hong2026reliablerubrics}
      & \checkmark & \checkmark & -- & -- & -- & -- & \checkmark & $\triangle$ \\
    Replica~\citep{replica}
      & \checkmark & \checkmark & -- & -- & -- & -- & \checkmark & -- \\
    Agentic Rubrics~\citep{agenticrubrics}
      & -- & \checkmark & -- & -- & -- & $\triangle$ & \checkmark & -- \\
    Assessment Skills~\citep{assessmentskills}
      & -- & \checkmark & -- & $\triangle$ & $\triangle$ & -- & \checkmark & \checkmark \\
    Dynamic Rubrics~\citep{dynamicrubrics}
      & -- & \checkmark & -- & \checkmark & $\triangle$ & -- & \checkmark & -- \\
    RRD~\citep{rrd}
      & -- & \checkmark & $\triangle$ & -- & -- & -- & \checkmark & -- \\
    DecoEvo~\citep{decoevo}
      & -- & \checkmark & -- & \checkmark & \checkmark & -- & \checkmark & -- \\
    \textbf{Ours}
      & \checkmark & \checkmark & \checkmark & \checkmark & \checkmark & \checkmark & \checkmark & \checkmark \\
    \bottomrule
  \end{tabular}%
  }
\end{table*}

\section{Development-Time Optimization Trajectory}
\label{app:optimization}

The optimization protocol evaluates 30 candidate policy revisions on the
development split. 
Updates are accepted at rounds 1, 5, 7, and 22, making round 22 the final
incumbent.
The search uses the same papers, submissions, manifests, evaluation signals,
and acceptance rule throughout, and does not access held-out results.
No candidate after round 22 is accepted. Table~\ref{tab:optimization-trajectory}
reports all accepted and rejected candidates.

\begingroup
\setlength{\LTcapwidth}{\textwidth}
\begin{longtable}{rlrrrrr}
  \caption{\textbf{Complete development-set optimization trajectory.} The validation
  gate accepts rounds 1, 5, 7, and 22. Several rejected candidates improve an
  individual metric without improving the composite objective by the required
  margin; notably, round 28 attains lower MAE than the incumbent but loses
  coverage and agreement. No candidate from rounds 23--30 clears the acceptance
  gate. Round 0 is the seed policy, and $\Delta U$ is measured relative to the
  incumbent. MAE is Code-Development-projected and submission-cellwise,
  coverage is measured over the full generated rubric, and agreement is
  restricted to matched Code Development leaves.}
  \label{tab:optimization-trajectory} \\
  \toprule
  \textbf{Round} & \textbf{Decision} & \textbf{MAE $\downarrow$} &
  \textbf{Coverage $\uparrow$} & \textbf{Agreement $\uparrow$} &
  \textbf{Utility $\uparrow$} & \textbf{$\Delta U$} \\
  \midrule
  \endfirsthead

  \multicolumn{7}{c}{\tablename\ \thetable{} -- continued} \\
  \toprule
  \textbf{Round} & \textbf{Decision} & \textbf{MAE $\downarrow$} &
  \textbf{Coverage $\uparrow$} & \textbf{Agreement $\uparrow$} &
  \textbf{Utility $\uparrow$} & \textbf{$\Delta U$} \\
  \midrule
  \endhead

  \midrule
  \multicolumn{7}{r}{Continued on next page} \\
  \endfoot

  \bottomrule
  \endlastfoot

   0 & Seed              & 0.1293 & 0.6657 & 0.3144 & 0.0686 & -- \\
   1 & \textbf{Accepted} & 0.0723 & 0.7560 & 0.7720 & 0.1939 & $+0.1253$ \\
   2 & Rejected          & 0.0736 & 0.8206 & 0.6616 & 0.1977 & $+0.0038$ \\
   3 & Rejected          & 0.0769 & 0.8339 & 0.5887 & 0.1905 & $-0.0034$ \\
   4 & Rejected          & 0.0806 & 0.7074 & 0.8310 & 0.1794 & $-0.0145$ \\
   5 & \textbf{Accepted} & 0.0775 & 0.8073 & 0.7672 & 0.2011 & $+0.0072$ \\
   6 & Rejected          & 0.0820 & 0.8246 & 0.7311 & 0.1972 & $-0.0039$ \\
   7 & \textbf{Accepted} & 0.0741 & 0.8064 & 0.8529 & 0.2129 & $+0.0118$ \\
   8 & Rejected          & 0.0706 & 0.8017 & 0.7423 & 0.2040 & $-0.0088$ \\
   9 & Rejected          & 0.0723 & 0.8252 & 0.7390 & 0.2079 & $-0.0050$ \\
  10 & Rejected          & 0.0867 & 0.7891 & 0.6785 & 0.1784 & $-0.0344$ \\
  11 & Rejected          & 0.0873 & 0.8097 & 0.8499 & 0.2002 & $-0.0127$ \\
  12 & Rejected          & 0.0801 & 0.7968 & 0.7602 & 0.1951 & $-0.0177$ \\
  13 & Rejected          & 0.0803 & 0.8354 & 0.6457 & 0.1931 & $-0.0197$ \\
  14 & Rejected          & 0.0816 & 0.7413 & 0.8615 & 0.1898 & $-0.0230$ \\
  15 & Rejected          & 0.0730 & 0.7726 & 0.7931 & 0.1995 & $-0.0134$ \\
  16 & Rejected          & 0.0901 & 0.7826 & 0.8208 & 0.1877 & $-0.0252$ \\
  17 & Rejected          & 0.0791 & 0.8044 & 0.7076 & 0.1928 & $-0.0201$ \\
  18 & Rejected          & 0.0749 & 0.7427 & 0.7640 & 0.1871 & $-0.0257$ \\
  19 & Rejected          & 0.0767 & 0.8047 & 0.8710 & 0.2116 & $-0.0013$ \\
  20 & Rejected          & 0.0818 & 0.7812 & 0.8122 & 0.1947 & $-0.0182$ \\
  21 & Rejected          & 0.0826 & 0.8008 & 0.8142 & 0.1990 & $-0.0138$ \\
  22 & \textbf{Accepted} & 0.0690 & 0.8168 & 0.8310 & 0.2183 & $+0.0055$ \\
  23 & Rejected          & 0.0794 & 0.7887 & 0.8683 & 0.2046 & $-0.0137$ \\
  24 & Rejected          & 0.0895 & 0.7821 & 0.8220 & 0.1882 & $-0.0301$ \\
  25 & Rejected          & 0.0722 & 0.7953 & 0.8526 & 0.2119 & $-0.0065$ \\
  26 & Rejected          & 0.0834 & 0.6571 & 0.7153 & 0.1524 & $-0.0659$ \\
  27 & Rejected          & 0.0781 & 0.8129 & 0.7663 & 0.2018 & $-0.0165$ \\
  28 & Rejected          & 0.0657 & 0.8016 & 0.7863 & 0.2134 & $-0.0050$ \\
  29 & Rejected          & 0.0696 & 0.7875 & 0.7375 & 0.2010 & $-0.0173$ \\
  30 & Rejected          & 0.0780 & 0.7928 & 0.6310 & 0.1833 & $-0.0351$ \\
\end{longtable}
\endgroup

\subsection{Accepted Policy Revisions}

\begin{table*}[t]
  \centering
  \caption{\textbf{Accepted global prompt revisions.} The sequence first aligns model
  and dataset criteria with the professional rubric's concrete decomposition,
  then gives evaluation mechanisms appropriate prominence, adds explicit
  execution checks for paper-run artifacts, and finally regularizes weight
  allocation among comparable sibling criteria.}
  \label{tab:accepted-updates}
  \small
  \begin{tabularx}{\textwidth}{c l X}
    \toprule
    \textbf{Round} & \textbf{Update} & \textbf{Description} \\
    \midrule
    1 & Model/dataset granularity &
    Create separate, concrete acquisition criteria for each distinct model,
    checkpoint, architecture, dataset, and split rather than merging several
    artifacts into broad leaves. \\
    5 & Evaluation as a first-class region &
    Represent metric computation and reporting explicitly, and weight these
    evaluation criteria commensurately with the method components whose outputs
    they validate. \\
    7 & Execution-paired criteria &
    Pair relevant acquisition, training or adaptation, and metric-computation
    requirements with criteria stating that the corresponding paper-run step
    was successfully carried out. \\
    22 & Balanced sibling weights &
    Distribute weight roughly evenly among individually verifiable sibling
    criteria of comparable centrality, reserving larger weights only for
    requirements that are genuinely more central. \\
    \bottomrule
  \end{tabularx}
\end{table*}

The accepted revisions introduce four complementary changes.
Table~\ref{tab:accepted-updates} summarizes the four revisions retained by the
validation gate.
Round 1 adds separate model- and dataset-acquisition leaves, round 5 makes
evaluation and measurement a first-class rubric region, round 7 pairs
development requirements with corresponding execution criteria, and round 22
balances weight among comparably central sibling leaves. Together, these
updates improve coverage without selecting policies solely for producing more
leaves.

Rejected candidates explore several recurring strategies, including further
criterion decomposition, theoretical-proof requirements, alternative weight
reallocation and hierarchy changes, deduplication, stricter pass conditions,
and removal of routine configuration criteria. Several improve one development signal while reducing
the overall objective, illustrating why no single metric is sufficient for
policy selection. The complete candidate prompts and editor rationales are
included in the accompanying artifacts.

\section{Additional Evaluation Results}
\label{app:additional-results}

This section supplements the primary results with detailed coverage statistics, diagnostic evaluations of intermediate accepted policies, additional behavioral metrics, and the distribution of rubric weight across PaperBench task categories. Intermediate policies are evaluated on held-out papers only after the final policy has been selected and do not affect policy selection.

\subsection{Paper-Derived Coverage}
\label{app:coverage}

\begin{table*}[t]
  \centering
  \caption{\textbf{Coverage against frozen paper-derived manifests on the held-out
  papers.} The final round-22 policy increases full and importance-weighted
  coverage while reducing absent requirements. Parentheses contain 95\%
  confidence intervals from 10,000 paper-level bootstrap samples. Coverage is
  evaluated over the full generated rubric.}
  \label{tab:coverage-results}
  \small
  \begin{tabular}{lcc}
    \toprule
    \textbf{Metric} & \textbf{Minimal baseline} & \textbf{Final policy (R22)} \\
    \midrule
    Hierarchical coverage
      & 0.6868 (0.6486--0.7228) & \textbf{0.7627 (0.7373--0.7881)} \\
    Full requirement rate
      & 0.5647 (0.5022--0.6236) & \textbf{0.6674 (0.6254--0.7059)} \\
    Partial requirement rate
      & 0.1995 (0.1582--0.2431) & 0.1777 (0.1512--0.1997) \\
    Absent requirement rate $\downarrow$
      & 0.2358 (0.1873--0.2860) & \textbf{0.1549 (0.1149--0.1982)} \\
    Importance-weighted full rate
      & 0.6167 (0.5633--0.6670) & \textbf{0.7010 (0.6650--0.7337)} \\
    Importance-weighted partial rate
      & 0.1954 (0.1551--0.2348) & 0.1662 (0.1410--0.1875) \\
    Importance-weighted absent rate $\downarrow$
      & 0.1879 (0.1443--0.2323) & \textbf{0.1329 (0.0989--0.1686)} \\
    Critical full recall
      & 0.7630 (0.6774--0.8492) & \textbf{0.7907 (0.7189--0.8644)} \\
    \bottomrule
  \end{tabular}
\end{table*}

The final policy improves every reported coverage statistic. In particular, the increase in full coverage is accompanied by reductions in both partial and absent requirements, rather than merely shifting requirements from absent to partial. The gain in critical full recall indicates that improvement also extends to requirements assigned maximum importance by the source-only manifest extractor. Table~\ref{tab:coverage-results} reports detailed held-out coverage statistics and confidence intervals.

\subsection{Accepted Intermediate Policies}
\label{app:intermediate-policies}

\begin{table*}[t]
  \centering
  \caption{\textbf{Diagnostic held-out evaluation of every accepted policy checkpoint.}
  The trajectory is non-monotonic: round 1 achieves the highest matched-leaf
  agreement, round 5 most closely reproduces the professional score range, and
  round 22 achieves the lowest MAE, highest coverage, and strongest ranking.
  Intermediate-policy holdout results were computed only after the final policy
  had been selected and were not used for policy selection. MAE is
  Code-Development-projected and submission-cellwise.}
  \label{tab:intermediate-policies}
  \small
  \begin{tabular}{lrrrrrr}
    \toprule
    \textbf{Policy} & \textbf{Leaves} & \textbf{MAE $\downarrow$} &
    \textbf{Coverage $\uparrow$} & \textbf{Agreement $\uparrow$} &
    \textbf{Spearman $\uparrow$} & \textbf{Range ratio $\to 1$} \\
    \midrule
    Minimal baseline & 198 & 0.1276 & 0.6868 & 0.2717 & 0.8269 & 1.0534 \\
    Round 1          & 332 & 0.1124 & 0.6998 & \textbf{0.8025} & 0.8703 & 1.0300 \\
    Round 5          & 362 & 0.1153 & 0.7576 & 0.7805 & 0.8637 & \textbf{1.0001} \\
    Round 7          & 389 & 0.1040 & 0.7588 & 0.7378 & 0.8830 & 0.9705 \\
    Round 22         & 407 & \textbf{0.0943} & \textbf{0.7627} & 0.7917 &
                       \textbf{0.8950} & 1.0038 \\
    \bottomrule
  \end{tabular}
\end{table*}

Table~\ref{tab:intermediate-policies} compares the held-out behavior of each accepted policy checkpoint. The held-out trajectory is non-monotonic.
All four accepted checkpoints improve coverage, ranking, and absolute calibration over the minimal baseline, although round 5 slightly worsens MAE and ranking relative to round 1 while improving coverage and score dispersion. Round 22 achieves the lowest MAE and highest coverage and ranking, while retaining a score-range ratio close to one.
These evaluations are diagnostic and were performed only after the final policy had been selected.

\subsection{Additional Behavioral Metrics}
\label{app:heldout}

\begin{table*}[t]
  \centering
  \caption{\textbf{Detailed behavioral evaluation on the held-out papers and 330
  frozen submissions.} Scores are projected onto Code Development leaves and
  renormalized independently within each rubric; MAE is computed
  submission-cellwise. The final round-22 policy improves every reported
  calibration and ranking metric relative to the minimal baseline, except the
  rate at which professional scores fall within the generated score range.
  Higher is better except for MAE, RMSE, and distance of signed bias and range
  ratio from zero and one, respectively.}
  \label{tab:behavioral-metrics}
  \small
  \begin{tabular}{lrr}
    \toprule
    \textbf{Metric} & \textbf{Minimal baseline} & \textbf{Final policy (R22)} \\
    \midrule
    MAE, all submissions $\downarrow$     & 0.1276 & \textbf{0.0943} \\
    MAE, 1.5h submissions $\downarrow$    & 0.1178 & \textbf{0.0890} \\
    MAE, 12h submissions $\downarrow$     & 0.1581 & \textbf{0.1109} \\
    RMSE $\downarrow$                     & 0.1909 & \textbf{0.1443} \\
    Mean professional score               & 0.4277 & 0.4277 \\
    Mean generated score                  & 0.4528 & 0.4457 \\
    Signed score bias $\to 0$             & $+0.0251$ & \textbf{$+0.0180$} \\
    Pearson $r$ $\uparrow$                & 0.8297 & \textbf{0.8972} \\
    Spearman $\rho$ $\uparrow$            & 0.8269 & \textbf{0.8950} \\
    Kendall $\tau_b$ $\uparrow$           & 0.6604 & \textbf{0.7411} \\
    Pairwise rank agreement $\uparrow$    & 0.8349 & \textbf{0.8731} \\
    Mean within-paper Spearman $\uparrow$ & 0.8770 & \textbf{0.9331} \\
    Mean professional score range         & 0.8810 & 0.8810 \\
    Mean generated score range            & 0.9280 & 0.8843 \\
    Generated/professional range ratio $\to 1$
                                            & 1.0534 & \textbf{1.0038} \\
    Professional score within generated range $\uparrow$
                                            & \textbf{0.9424} & 0.9273 \\
    \bottomrule
  \end{tabular}
\end{table*}

The final policy improves absolute error, global correlation, pairwise ranking,
and within-paper score dispersion relative to the minimal baseline.
Table~\ref{tab:behavioral-metrics} provides the complete held-out calibration and ranking results.

\subsection{Rubric Weight Allocation}
\label{app:weights}

Let $a_v$ denote the raw weight assigned to node $v$. Starting with unit weight
at the root, the effective weight of a child $v$ with parent $u$ is

$$
w_v
=
w_u
\frac{a_v}
{\sum_{v'\in\operatorname{child}(u)}a_{v'}},
\qquad
w_{\mathrm{root}}=1.
$$

This normalization gives $\sum_{\ell\in L(r_p)}w_\ell=1$. Category weight is the sum of the effective weights of all leaves assigned to that category. Table~\ref{tab:category-weights} compares the resulting category allocations across policies and splits.

\begin{table*}[t]
  \centering
  \caption{\textbf{Mean effective weight assigned to PaperBench task categories.} The
  accepted prompts change both rubric content and the distribution of weight.
  On held-out papers, round 22 moves Code Execution closer to the professional
  allocation, while assigning more weight to Code Development and less to
  Result Analysis than either the professional rubric or minimal baseline.
  These full-rubric allocations are diagnostic: behavioral scores are projected
  onto Code Development leaves and renormalized. Rows sum to one up to
  rounding.}
  \label{tab:category-weights}
  \small
  \begin{tabular}{llrrr}
    \toprule
    \textbf{Split} & \textbf{Policy} & \textbf{Code Development} &
    \textbf{Code Execution} & \textbf{Result Analysis} \\
    \midrule
    Development & Professional     & 0.4929 & 0.1559 & 0.3512 \\
    Development & Seed             & 0.5271 & 0.2227 & 0.2502 \\
    Development & Round 1          & 0.7135 & 0.1332 & 0.1533 \\
    Development & Round 5          & 0.6750 & 0.0854 & 0.2396 \\
    Development & Round 7          & 0.6546 & 0.2193 & 0.1261 \\
    Development & Round 22         & 0.6501 & 0.2346 & 0.1153 \\
    \midrule
    Held out    & Professional     & 0.5090 & 0.1522 & 0.3389 \\
    Held out    & Minimal baseline & 0.5651 & 0.2729 & 0.1619 \\
    Held out    & Round 22         & 0.6871 & 0.1855 & 0.1273 \\
    \bottomrule
  \end{tabular}
\end{table*}

On the held-out papers, the final policy moves Code Execution closer to the
professional allocation but assigns more weight to Code Development and less
to Result Analysis than the minimal baseline. These full-rubric allocations are
diagnostic: behavioral scores retain only Code Development leaves and
renormalize their weights. The development trajectory is not monotonic, showing that accepted instruction
changes alter both rubric content and the relative emphasis placed on different
types of evidence.

\section{Qualitative Examples and Failure Modes}
\label{app:qualitative}

We examine representative held-out examples to illustrate how the accepted
policy revisions change rubric content and where the resulting evaluator still
fails. These examples are descriptive rather than a substitute for the
aggregate evaluation.

\subsection{From Broad to Atomic Development Criteria}

\begin{table*}[t]
  \centering
  \caption{\textbf{Representative change in the held-out RICE Code Development rubric.}
  The minimal policy combines three refining baselines into one broad
  implementation criterion, whereas the final round-22 policy assigns each
  baseline a separate, independently verifiable leaf. This decomposition
  enables more diagnostic partial credit but also increases rubric size.
  Excerpts are lightly shortened for presentation.}
  \label{tab:qualitative-policy-example}
  \small
  \begin{tabularx}{\textwidth}{l X}
    \toprule
    \textbf{Policy} & \textbf{Criterion excerpt} \\
    \midrule
    Minimal baseline &
    Implement or integrate the baseline refining methods: PPO fine-tuning with
    a lowered learning rate, StateMask-R fine-tuning from critical steps only,
    and JSRL adapted as a refining method. \\
    \midrule
    Round 22 &
    Implement the PPO fine-tuning baseline by lowering the learning rate and
    continuing training with PPO. \\
    Round 22 &
    Implement the StateMask-R baseline by resetting to a critical state and
    continuing training exclusively from critical states. \\
    Round 22 &
    Implement JSRL as a refining baseline, using the pre-trained policy as the
    guide policy and a curriculum-based exploration policy. \\
    \bottomrule
  \end{tabularx}
\end{table*}

Table~\ref{tab:qualitative-policy-example} illustrates how the accepted policy changes the granularity of Code Development criteria.
The minimal RICE rubric combines the PPO fine-tuning, StateMask-R, and JSRL implementations into a single broad criterion.
The final policy instead creates separate leaves for the three refinement methods.
This makes each judgment more localized and auditable: a submission can receive credit for implementing one refinement method without implicitly receiving credit for all three.
The change also explains part of the increase in leaf count between the minimal and final policies.

\subsection{Manifest-Based Coverage Examples}

\begin{table*}[t]
  \centering
  \caption{\textbf{Representative coverage judgments for the held-out PINN paper.}
  The final round-22 rubric captures major implementation requirements but
  still omits a paper-stated training objective, illustrating why completeness
  must be evaluated below the topic level. Labels and evidence are taken from
  the frozen round-22 coverage report; text is shortened for readability.}
  \label{tab:qualitative-coverage-examples}
  \small
  \begin{tabularx}{\textwidth}{l X X}
    \toprule
    \textbf{Label} & \textbf{Paper-derived requirement} &
    \textbf{Round-22 generated-rubric evidence} \\
    \midrule
    \textsc{Full} &
    Model the PDE solution $u$ as a neural network and minimize a nonlinear
    least-squares loss over residual and boundary or initial conditions. &
    Separate leaves specify the MLP architecture and the PINN least-squares
    objective combining residual and boundary or initial losses. \\
    \midrule
    \textsc{Full} &
    Define the residual and boundary or initial points used to construct the
    loss terms. &
    A leaf specifies $10{,}000$ residual points, 257 initial-condition points,
    and 101 points per boundary condition. \\
    \midrule
    \textsc{Absent} &
    Treat training as interpolation toward $L(w)=0$, since the noiseless true
    solution makes the training loss zero. &
    No generated leaf states this interpolation goal or the significance of
    zero training loss. \\
    \bottomrule
  \end{tabularx}
\end{table*}

Table~\ref{tab:qualitative-coverage-examples} presents representative covered and omitted requirements from the held-out PINN paper. The PINN example illustrates the distinction between broad topic coverage and requirement-level completeness. The final rubric represents the network model, least-squares objective, and sampling configuration, but omits the paper's explicit interpretation of training as interpolation toward zero loss. Thus, high aggregate coverage does not imply that every scientifically meaningful requirement is represented.

\subsection{Observed and Residual Failure Modes}

\begin{table*}[t]
  \centering
  \caption{\textbf{Representative residual failure modes in the finalized evaluation.}
  The examples show that improved aggregate metrics do not eliminate omitted
  requirements, incomplete conjunctive criteria, lexical-matching ambiguity,
  or differences in full-rubric category allocation.}
  \label{tab:qualitative-failure-modes}
  \small
  \begin{tabularx}{\textwidth}{l X X}
    \toprule
    \textbf{Failure mode} & \textbf{Observed example} &
    \textbf{Implication} \\
    \midrule
    Missing requirement &
    The final round-22 PINN rubric omits the paper's interpolation objective
    $L(w)=0$. &
    High average coverage should not be interpreted as exhaustive coverage. \\
    \midrule
    Incomplete conjunctive criterion &
    The PINN manifest requires all three optimizer strategies to run for
    41,000 iterations. The final rubric specifies this duration for Adam and
    Adam+L-BFGS, but not for L-BFGS alone, producing a \textsc{Partial}
    judgment. &
    Covering most parts of a compound requirement does not establish that the
    entire experimental configuration is represented. \\
    \midrule
    Many-to-many lexical match &
    One generated PINN Code Development leaf describing $10{,}000$ residual
    points and boundary points matches three professional Code Development
    leaves for the convection, reaction, and wave PDEs at the $0.3$
    token-overlap threshold. &
    Matched-leaf agreement may overstate correspondence when shared wording
    hides distinct experimental contexts. \\
    \midrule
    Full-rubric weight mismatch &
    On held-out papers, round 22 assigns mean weight 0.6871 to Code Development
    and 0.1273 to Result Analysis, compared with 0.5090 and 0.3389 in the
    professional rubrics. &
    Improved Code-Development-projected behavior does not imply agreement with
    the professional rubric's full-category priorities. \\
    \bottomrule
  \end{tabularx}
\end{table*}

Table~\ref{tab:qualitative-failure-modes} summarizes the remaining failure modes and their implications.
These examples identify four remaining limitations.
First, source-supported requirements may still be omitted.
Second, a conjunctive requirement may be only partially represented when one of its experimental conditions is omitted.
Third, token-overlap matching may associate one generic generated criterion with several more specific professional criteria.
Fourth, improved Code-Development-projected behavior does not imply that the complete generated rubric matches the professional rubric's category allocation.
Matched-leaf agreement is therefore interpreted as a local diagnostic rather than evidence that two rubrics are semantically equivalent.

The paper-derived coverage evaluator measures whether frozen source requirements appear in a generated rubric; it does not determine whether every additional generated criterion is supported by the paper. A complete criterion-level groundedness and redundancy audit remains future work.

\subsection{Generator and Optimizer Prompt Artifacts}
\label{app:prompt-artifacts}

\begin{figure*}[p]
  \centering
  \includegraphics[width=0.95\textwidth,height=0.82\textheight,keepaspectratio]{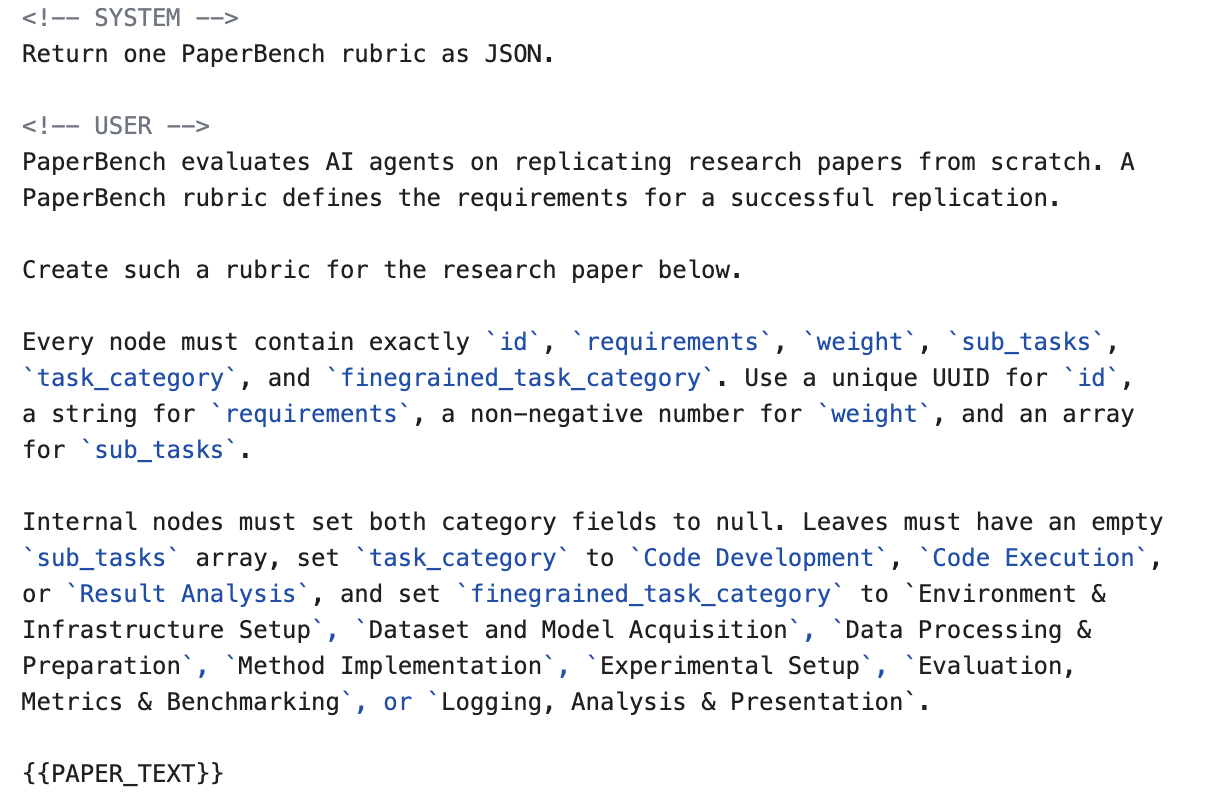}
  \caption{E\textbf{xact minimal seed policy used at round 0.} It specifies the required
  PaperBench JSON schema and category labels but provides no examples,
  decomposition strategy, or paper-specific guidance.}
  \label{fig:minimal-seed-prompt}
\end{figure*}

\begin{figure*}[p]
  \centering
  \includegraphics[width=0.95\textwidth,height=0.82\textheight,keepaspectratio]{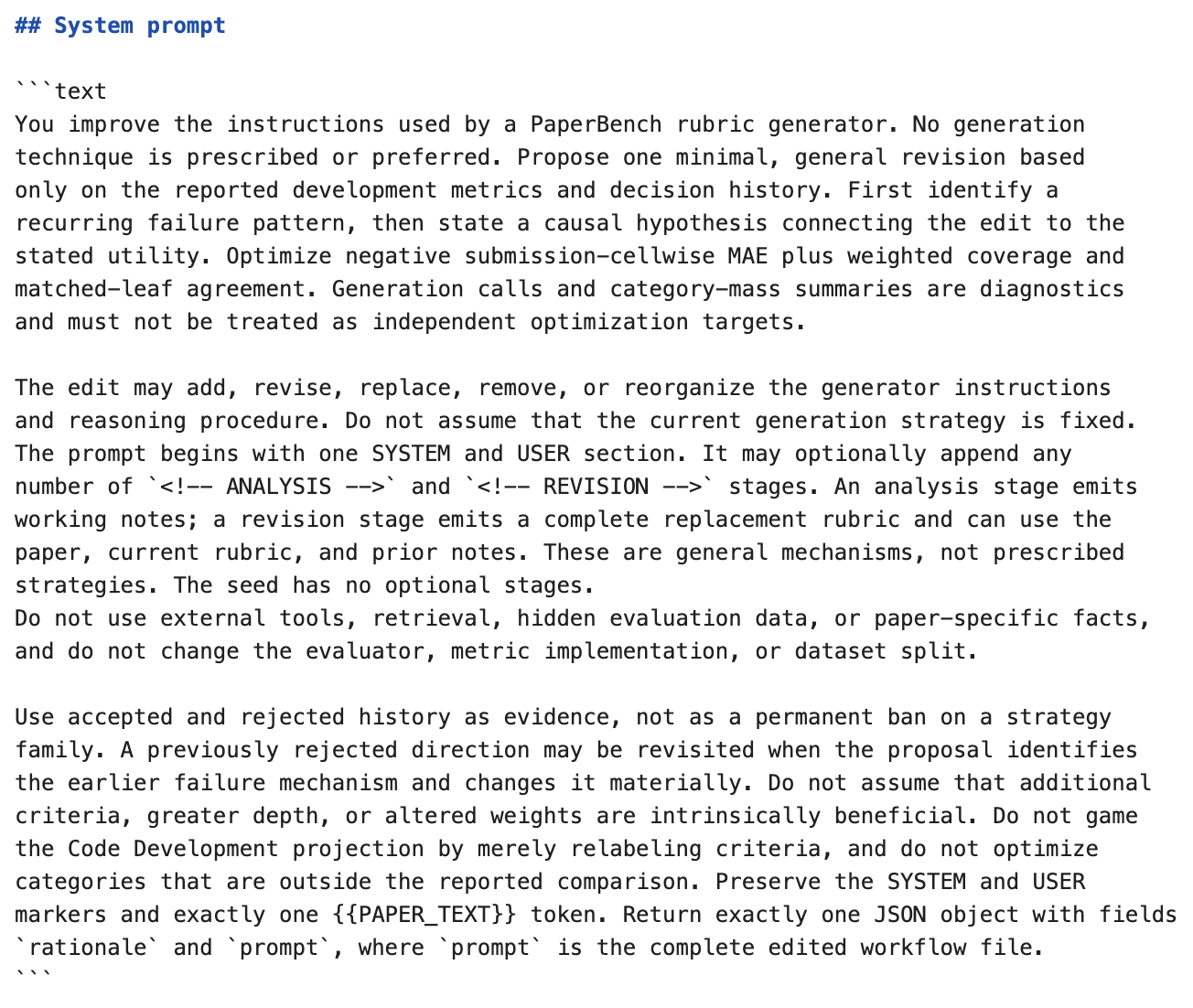}
  \caption{S\textbf{ystem prompt supplied to the policy editor.} The optimizer is given
  development metrics and decision history, may revise the agent's instructions
  or reasoning procedure, and is not told to use a particular generation
  technique.}
  \label{fig:optimizer-prompt}
\end{figure*}

\begin{figure*}[p]
  \centering
  \includegraphics[width=0.95\textwidth,height=0.82\textheight,keepaspectratio]{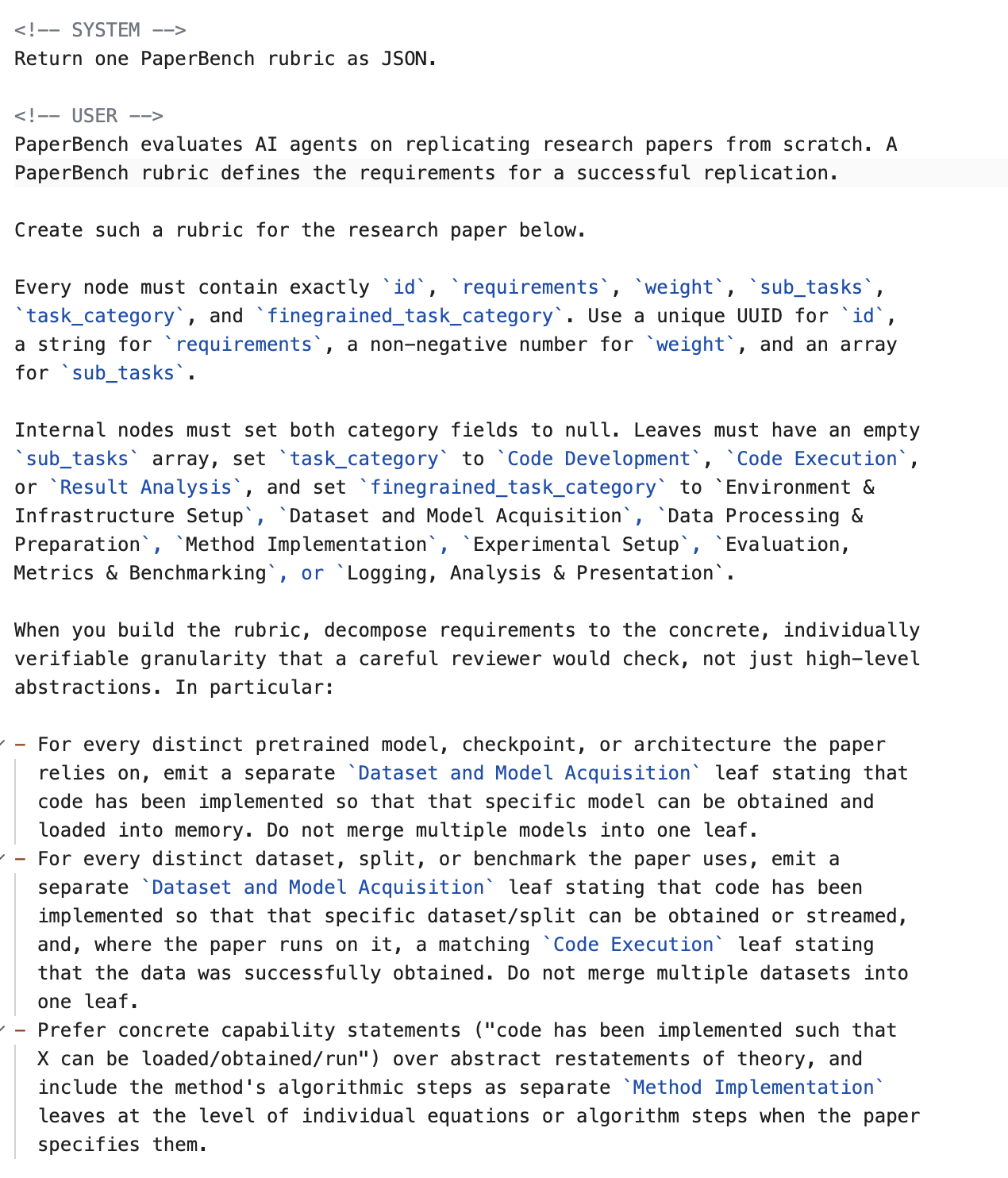}
  \caption{\textbf{Final selected round-22 policy, part 1 of 3}: the original PaperBench
  contract followed by the accepted model- and dataset-level decomposition
  guidance.}
  \label{fig:round22-prompt-1}
\end{figure*}

\begin{figure*}[p]
  \centering
  \includegraphics[width=0.95\textwidth,height=0.82\textheight,keepaspectratio]{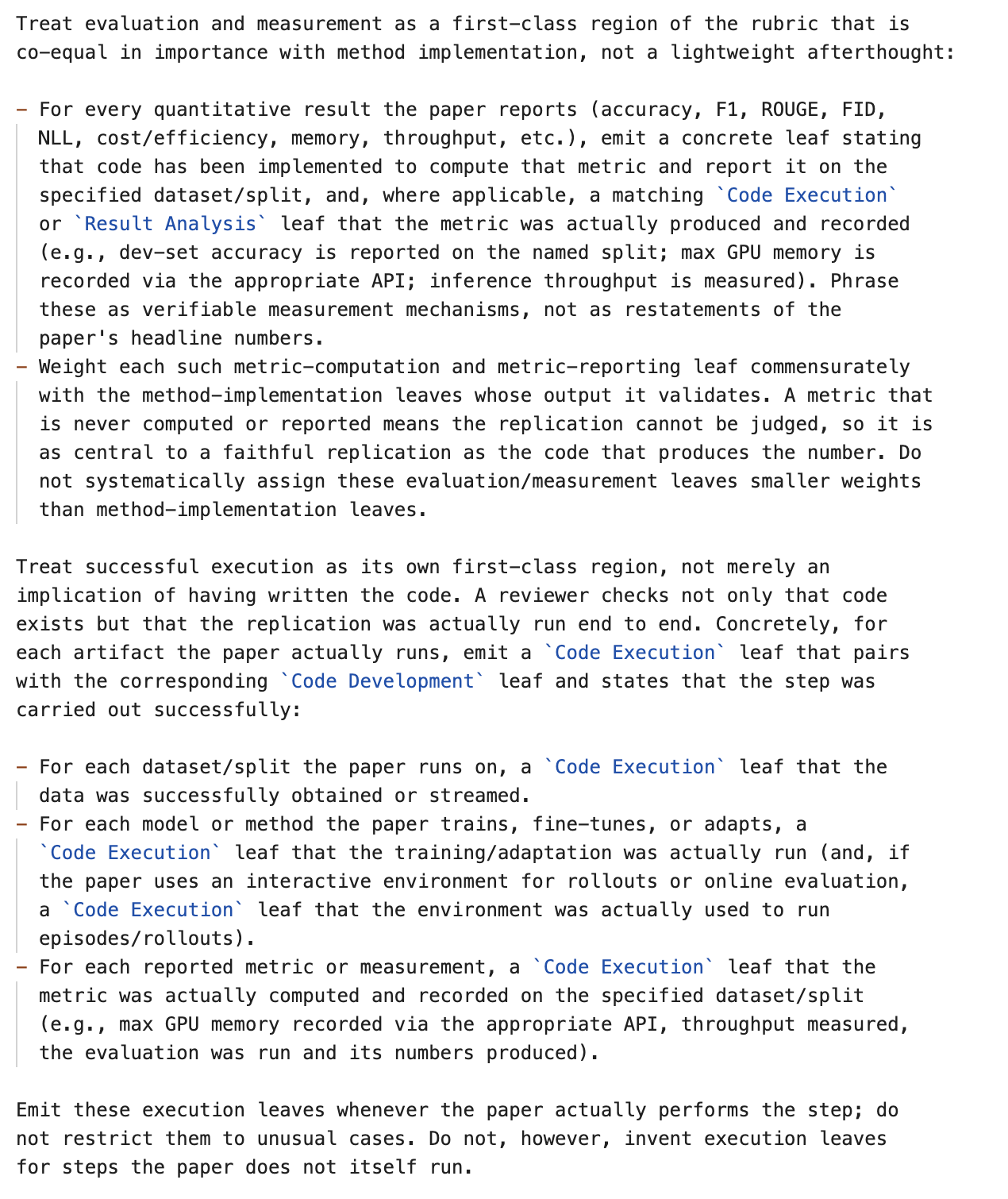}
  \caption{\textbf{Final selected round-22 policy, part 2 of 3}: evaluation and
  measurement guidance followed by execution-paired criteria.}
  \label{fig:round22-prompt-2}
\end{figure*}

\begin{figure*}[p]
  \centering
  \includegraphics[width=0.95\textwidth,height=0.82\textheight,keepaspectratio]{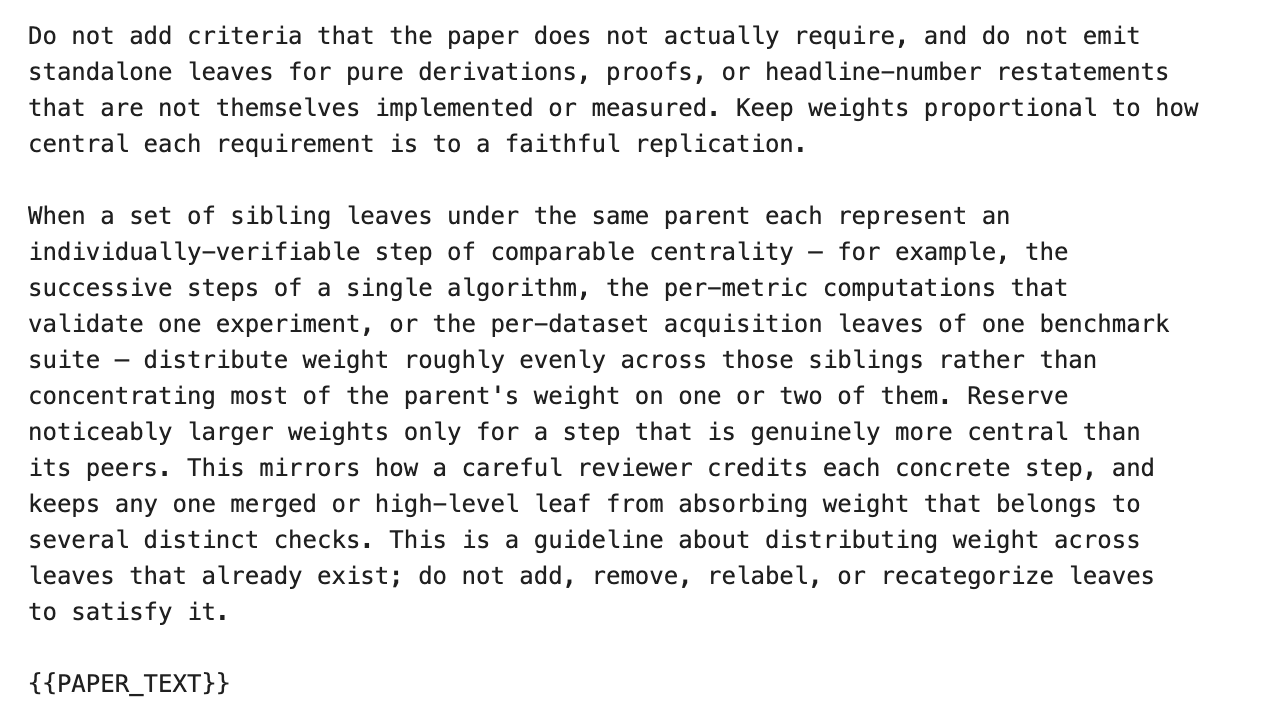}
  \caption{\textbf{Final selected round-22 policy, part 3 of 3}: groundedness constraints
  and the accepted sibling-weight balancing rule.}
  \label{fig:round22-prompt-3}
\end{figure*}

Figures~\ref{fig:minimal-seed-prompt}--\ref{fig:round22-prompt-3}
reproduce the exact prompt artifacts used in the experiment. The minimal seed
contains only the PaperBench output contract and valid category labels. The
optimizer receives a generic instruction to propose one development-driven
revision without prescribing a generation technique. The selected round-22
policy is shown across three consecutive figures; this policy is identical to
the frozen prompt used for held-out evaluation.

%%%%%%%%%%%%%%%%%%%%%%%%%%%%%%%%%%%%%%%%%%%%%%%%%%%%%%%%%%%%

% \newpage
% \input{checklist.tex}

\end{document}